\documentclass[runningheads]{llncs}
\usepackage[T1]{fontenc}
\usepackage{newtxtext}
\usepackage[varvw]{newtxmath}
\usepackage{graphicx}
\usepackage{amsmath}
\usepackage{booktabs}
\usepackage{tikz}
\usetikzlibrary{positioning,arrows.meta}
\usepackage[hidelinks,bookmarks=true,bookmarksnumbered=true,bookmarksopen=true,bookmarksdepth=2,pdfpagemode=UseOutlines]{hyperref}
\usepackage{color}

\graphicspath{{figures/}}

\begin{document}
\newcommand{\nSeeds}{5}
\newcommand{\propTP}{16}
\newcommand{\propFP}{242}
\newcommand{\propFlag}{258}
\newcommand{\propRecall}{0.727}
\newcommand{\propPrec}{0.062}
\newcommand{\propFone}{0.114}
\newcommand{\propLoad}{0.91}
\newcommand{\propAcc}{99.13}
\newcommand{\constAcc}{99.92}
\newcommand{\propRecallMean}{0.78}
\newcommand{\propRecallSd}{0.04}
\newcommand{\propPrecMean}{0.063}
\newcommand{\propLoadMean}{1.00}
\newcommand{\propLoadSd}{0.23}
\newcommand{\liftOne}{81}
\newcommand{\liftHalf}{201}
\newcommand{\liftTenth}{957}
\newcommand{\liftFifth}{716}
\newcommand{\recHalf}{0.76}
\newcommand{\recTenth}{0.29}
\newcommand{\recFifth}{0.68}
\newcommand{\precTenth}{0.74}
\newcommand{\precFifth}{0.55}
\newcommand{\propAP}{0.504}
\newcommand{\propAPsd}{0.037}
\newcommand{\propROC}{0.932}
\newcommand{\propBootRecLo}{0.55}
\newcommand{\propBootRecHi}{0.91}
\newcommand{\propBootAPLo}{0.33}
\newcommand{\propBootAPHi}{0.79}
\newcommand{\apWin}{0.282}
\newcommand{\recWin}{0.80}
\newcommand{\rocWin}{0.932}
\newcommand{\apDense}{0.526}
\newcommand{\recDense}{0.76}
\newcommand{\rocDense}{0.949}
\newcommand{\apIF}{0.254}
\newcommand{\recIF}{0.77}
\newcommand{\rocIF}{0.975}
\newcommand{\apOCSVM}{0.387}
\newcommand{\recOCSVM}{0.82}
\newcommand{\rocOCSVM}{0.978}

\title{Unsupervised LSTM-Autoencoder for Credit Card Fraud Screening under a Fixed Review Budget}

\titlerunning{LSTM-Autoencoder Fraud Screening under a Fixed Review Budget}

\author{Hong Nhung Nguyen\inst{1} \and
Le Thi Thanh An\inst{2,3}\thanks{Corresponding author.}}

\authorrunning{H. N. Nguyen and L. T. T. An}

\institute{Hanyang University, South Korea\\
\email{nhungnguyen.uet@gmail.com}
\and
University of Economics and Law, Ho Chi Minh City, Vietnam
\and
Vietnam National University, Ho Chi Minh City, Vietnam\\
\email{anltt@uel.edu.vn}}

\maketitle

\begin{abstract}
Card issuers can review only a small fraction of transactions manually, while fraud is
rare and confirmed late. We ask how much fraud an unsupervised detector can place
within such a review budget. An LSTM autoencoder is trained on normal transactions
only and flags those it reconstructs poorly; input features are pre-selected with
training labels, but no labels are needed at scoring time. On a public card dataset,
with the most recent period held out for testing and the alarm threshold fixed on
earlier validation data, reviewing about 1\% of transactions catches nearly four in
five frauds, and a flagged transaction is roughly 80 times more likely to be
fraudulent than one picked at random. Tighter budgets concentrate fraud further: at
about one transaction in a thousand, roughly two thirds of frauds are caught, and more
than half of the alerts are genuine. Isolation Forest, a One-Class Support Vector
Machine and a dense autoencoder catch a similar share of frauds. The dense
autoencoder, about ten times smaller, ranks frauds as well as the LSTM model, and shows that adding preceding transactions as context is not necessary in this data. The results suggest a way for financial institutions to save time and money on hardware infrastructure.
\end{abstract}

\section{Introduction}
\label{sec:introduction}

Card fraud imposes losses estimated in the tens of billions of dollars annually, and
the move of retail payments onto digital channels has widened the attack surface
faster than manual review capacity has grown. Automated screening is therefore not
optional, and machine learning has become the standard instrument.

Two properties of the problem shape any realistic solution. First, the class distribution is extremely skewed: confirmed frauds are a fraction of a percent of transactions. Second, labels are scarce and delayed—a transaction is confirmed as
fraudulent only after a chargeback or an investigation, so a supervised model is
always trained on a lagging and partial view of the fraud population. Both properties
argue for methods that learn what normal behavior looks like and treat departures
from it as suspicious, rather than methods that learn a decision boundary from
labeled fraud.

Autoencoders are a natural fit. An autoencoder trained to reconstruct its own input
learns a compressed representation of the regularities in the data; inputs that the
model reconstructs poorly are, by construction, inputs unlike those it was trained
on. Reconstruction error then serves as an anomaly score that requires no labels at
scoring time \cite{chalapathy2019deeplearninganomalydetection}. Long Short-Term
Memory (LSTM) networks \cite{hochreiter1997long} are a common choice for the encoder
and decoder because their gates allow them to model order and context when
transactions are presented as sequences.

Reported results for such detectors are hard to compare and often hard to trust.
Work on imbalanced detection problems is persistently vulnerable to a reporting
failure in which a headline accuracy figure conceals a model that is no better than a
trivial constant predictor: at a fraud rate of 0.173\%, predicting ``normal''
everywhere scores 99.83\% accuracy while detecting nothing. Results are also
inflated when data are resampled or features selected before the train/test split,
when the test set is drawn at random rather than from a later period, or when no
simple baseline is reported. What a practitioner needs to know- how many frauds a
detector places within the review capacity of an analyst team, on transactions it
has never seen- is rarely reported.

We address that gap with three research questions:
\begin{itemize}
\item[\textbf{RQ1}] Under a leakage-free temporal protocol, what share of frauds does
an unsupervised LSTM-autoencoder place within a fixed review budget, and at what
precision?
\item[\textbf{RQ2}] Does it outperform standard unsupervised detectors trained on the
same inputs?
\item[\textbf{RQ3}] Does adding temporal context from the transaction stream improve
detection when, as here, the data carry no cardholder identifier?
\end{itemize}

LSTM-autoencoders are an established family of anomaly detectors, and we do not claim
a new architecture. The contribution of this paper is an evaluation designed to be
verifiable: every number refers to a held-out period that follows the training data in
time, and the model is compared with the detectors a practitioner would try first.

\medskip\noindent\textbf{Contributions.}
\begin{itemize}
\item We evaluate an unsupervised LSTM-autoencoder for card fraud screening under a
leakage-free protocol: temporal split, feature selection and scaling on the training
partition only, training on normal transactions only, and a threshold fixed on the validation partition.
\item We report the actual test-set confusion counts, the precision-recall curve and
four review budgets, with variability over five seeds and bootstrap intervals.
\item We compare the model with Isolation Forest, One-Class SVM and a dense
autoencoder, and test whether a window of preceding transactions helps. It does not,
which we relate to the absence of cardholder identifiers.
\end{itemize}

The remainder of the paper is organized as follows. Section~\ref{sec:related}
reviews related work. Section~\ref{sec:method} describes the data, the preprocessing
pipeline, and the model. Section~\ref{sec:results} presents the experimental results.
Section~\ref{sec:conclusion} contains conclusions. Appendix~\ref{app:formulation} gives the full autoencoder and LSTM
formulations.

\section{Related Work}
\label{sec:related}

Classical statistical approaches to anomaly detection in financial series—ARIMA
models, Kalman filters, and moving-average thresholds—capture linear temporal
structure \cite{chandola2009anomaly,tsay2005analysis} but fall short on the
nonlinear, non-stationary behavior typical of payment data.

Machine learning methods relax that restriction. One-Class SVM
\cite{scholkopf2001estimating}, Isolation Forest \cite{liu2008isolation} and
clustering-based detectors \cite{ahmed2016survey} are all used for unlabeled
anomaly detection, but they generally require explicit feature engineering and do not
exploit sequential dependence.

Deep sequence models address that gap. LSTM networks \cite{hochreiter1997long} were
designed to retain long-range dependencies and have been applied directly to anomaly
detection \cite{malhotra2015long,hundman2018detecting}. LSTM-based autoencoders are
now a standard unsupervised choice \cite{malhotra2015long,MALEKI2021107443}: they are trained to
reconstruct normal behavior, and events marked by sudden volatility or regime shifts
produce high reconstruction error. Hybrid designs adding attention or dynamic
thresholding have been proposed to sharpen detection \cite{hundman2018detecting}; open-source libraries such as PyOD make many unsupervised detectors readily available \cite{zhao2019pyod}.

Within card fraud and closely related sequential anomaly detection, Jiang et al. \cite{jiang2023uaadfdnet} proposed
UAAD-FDNet, an unsupervised attention-based autoencoder with improved anomaly
localization. Ergen et al. \cite{ergen2017unsupervised} combined LSTM with One-Class
SVM for unsupervised and semi-supervised anomaly detection on sequential data. Branco et al.
\cite{branco2020interleaved} used interleaved sequence RNNs over transaction streams,
avoiding heavy feature engineering. Saravanan et al. \cite{saravanan2023tsigan}
proposed TSI-GAN, mapping series to images to expose complex patterns without
supervision. The shared advantages are independence from labels and suitability for
streaming deployment; the shared difficulties are high false-positive rates and the
sensitivity of results to the anomaly threshold—precisely the quantities we make
explicit in Section~\ref{sec:results}.

LSTM-autoencoder hybrids have also been applied outside finance. Hnamte et al.
\cite{paper1} combine an LSTM encoder-decoder with an autoencoder for network
intrusion detection, tuning the architecture on the CICIDS2017 and CSE-CIC-IDS2018
traffic corpora and comparing it against supervised DNN and CNN classifiers over
fifteen labeled attack categories. The present work differs in object, in learning
regime and in evaluation. The data here are anonymized card transactions whose
features are PCA components rather than labeled packet-flow statistics; the model is
trained on normal behavior only and assigns a continuous anomaly score instead of
predicting a class among known attack types; and because the positive class is three
orders of magnitude rarer than in the intrusion corpora, accuracy is uninformative,
so we report recall against an explicit review budget rather than a headline accuracy
figure. The shared architectural family is therefore the starting point, not the
contribution.

\section{Methodology}
\label{sec:method}

\subsection{Dataset}
\label{sec:dataset}

We use the public credit card fraud dataset released by the Machine Learning Group at
Université Libre de Bruxelles \cite{dal2015calibrating}, distributed via Kaggle. It
records transactions made by European cardholders over two days in September 2013.

The dataset contains \textbf{284{,}807 transactions}, of which \textbf{492 are
labeled fraudulent} --- a positive rate of \textbf{0.173\%}. Each record has 30
predictors. Twenty-eight of these, \texttt{V1}--\texttt{V28}, are principal
components released in place of the original variables for confidentiality; the
remaining two, \texttt{Time} (seconds elapsed since the first transaction in the
file) and \texttt{Amount}, are untransformed.

Two consequences follow and are carried through the rest of the paper. First, because
\texttt{V1}--\texttt{V28} are PCA projections, feature-level findings cannot be mapped
back to business-meaningful variables; statements about which components matter are
therefore descriptive only. Second, the file is a flat transaction log rather than a
per-cardholder series: there is no customer identifier. A sequence model could still
be given context by pairing each transaction with those that precede it in the global
stream ordered by \texttt{Time}. Such a window does not describe an individual
cardholder's history; at most it captures short-range structure in the stream as a
whole, such as a burst of unusual activity. The proposed model therefore scores each
transaction on its own, and we test separately in
Section~\ref{sec:results} whether a window of preceding transactions adds information.

\begin{figure}[htbp]
\centering
\includegraphics[width=0.55\linewidth]{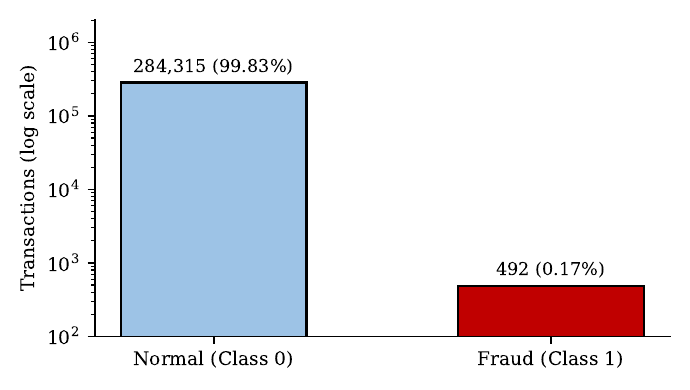}
\caption{Class distribution of the full dataset (log scale). Fraudulent transactions constitute 0.173\% of the data.}
\label{fig:data}
\end{figure}

Figure~\ref{fig:data} shows the class distribution.

\subsection{Preprocessing and Feature Selection}
\label{sec:preproc}

We state the supervision status of each step explicitly, because the model is
unsupervised at scoring time, but the pipeline that precedes it is not uniformly so.

The data are first sorted by \texttt{Time} and partitioned into training, validation,
and test sets in an 80/10/10 ratio, so that every test transaction occurs after every
training transaction. \emph{All} subsequent fitting steps are confined to the training
partition; the validation partition is used only for threshold selection, and the test
partition is untouched until final evaluation. This ordering matters: feature
selection or resampling performed on the pooled data would leak test-set label
information into the model and inflate every reported figure. Table~\ref{tab:split}
gives the size and class composition of each partition. Fraud is not uniformly spread
over the two days: the test partition, which covers the last 4.2 hours of the file,
contains only 22 frauds, and its fraud rate (0.077\%) is less than half that of the
full dataset. All test-set figures in Section~\ref{sec:results} refer to this partition.

\begin{table}[htbp]
\centering
\caption{Temporal partitions used in all experiments.}
\label{tab:split}
\begin{tabular}{lrrrr}
\toprule
\textbf{Partition} & \textbf{Time range (s)} & \textbf{Transactions} & \textbf{Frauds} & \textbf{Fraud rate} \\
\midrule
Training (80\%) & 0--145{,}247 & 227{,}845 & 417 & 0.183\% \\
Validation (10\%) & 145{,}248--157{,}640 & 28{,}481 & 53 & 0.186\% \\
Test (10\%) & 157{,}641--172{,}792 & 28{,}481 & 22 & 0.077\% \\
\midrule
Total & & 284{,}807 & 492 & 0.173\% \\
\bottomrule
\end{tabular}
\end{table}

Feature screening uses an ANOVA $F$-test (\texttt{f\_classif}) against the class
variable, retaining the nine highest-scoring components. This step \emph{does} consume
labels and is therefore supervised; it is applied to the training partition only. We
flag this explicitly because the model itself is unsupervised---the labels are used
to choose which inputs the autoencoder sees, never to tell it which transactions are
fraudulent. The retained components, in decreasing order of $F$, are \texttt{V17},
\texttt{V14}, \texttt{V12}, \texttt{V10}, \texttt{V16}, \texttt{V3}, \texttt{V7},
\texttt{V11} and \texttt{V4}; neither \texttt{Time} nor \texttt{Amount} is selected.
The nine features are standardized with a scaler fitted on the normal transactions of
the training partition, and the same transformation is applied to the validation and
test partitions. The same inputs are given to every model compared in
Section~\ref{sec:results}, so differences between models are not due to features.

\begin{figure}[htbp]
\centering
\includegraphics[width=0.52\linewidth]{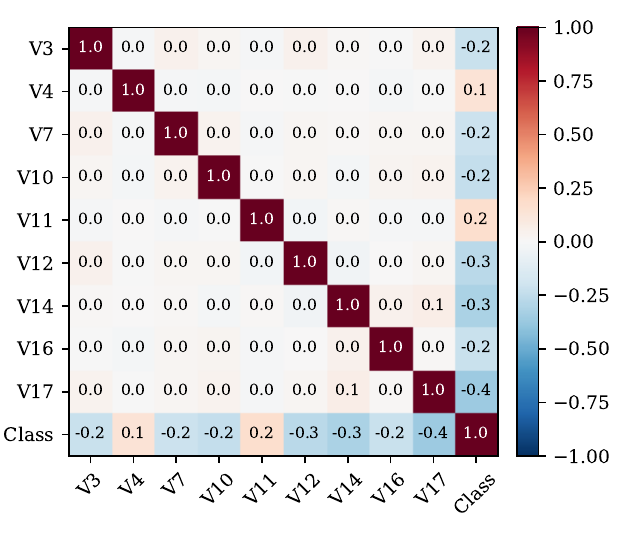}
\caption{Correlation among the nine retained features and the class label (training
partition).}
\label{fig:corr}
\end{figure}

Figure~\ref{fig:corr} shows the correlation structure of the retained features in
the training partition. Off-diagonal correlations are small, indicating little
redundancy among the selected components; each is weakly to moderately correlated
with the class label ($|r|$ between 0.14 and 0.36).

The autoencoder is trained on the \textbf{normal transactions of the training
partition only}. Fraudulent records are excluded from training so that the learned
representation describes legitimate behavior alone and fraud appears as
reconstruction failure. Class rebalancing (undersampling or SMOTE) is therefore not
applied; it would defeat the purpose of the method.

\subsection{Proposed LSTM-Autoencoder}
\label{sec:model}

\begin{figure}[htbp]
\centering
\resizebox{\linewidth}{!}{%
\begin{tikzpicture}[
  node distance=3.5mm and 3.5mm,
  box/.style={draw, rounded corners=2pt, align=center, font=\scriptsize, minimum height=10mm, inner sep=2pt, text width=17mm},
  pstep/.style={box, fill=green!7},
  enc/.style={box, fill=blue!8, text width=12mm},
  dec/.style={box, fill=orange!10, text width=12mm},
  io/.style={box, fill=gray!10, text width=15mm},
  arr/.style={-{Stealth[length=1.6mm]}, thick}]
\node[pstep] (p1) {Sort by \texttt{Time};\\split 80/10/10};
\node[pstep, right=of p1] (p2) {ANOVA top-9\\(train only)};
\node[pstep, right=of p2] (p3) {Standardize\\(normal train)};
\node[pstep, right=of p3] (p4) {Train AE on\\normal train};
\node[pstep, right=of p4] (p5) {$\tau$ = $(1-b)$ quantile\\of val scores};
\node[pstep, right=of p5, fill=red!8] (p6) {Score test;\\flag if $s_t>\tau$};
\foreach \a/\b in {p1/p2,p2/p3,p3/p4,p4/p5,p5/p6} \draw[arr] (\a) -- (\b);
\node[font=\scriptsize\bfseries, anchor=south west] at ([yshift=1mm]p1.north west) {(a) Evaluation pipeline};
\node[io, below=13mm of p1] (in) {Transaction $x_t$\\$1\times 9$};
\node[enc, right=of in] (e1) {LSTM\\32 units};
\node[enc, right=of e1] (e2) {LSTM\\8 units\\(bottleneck)};
\node[dec, right=of e2] (d1) {LSTM\\8 units};
\node[dec, right=of d1] (d2) {LSTM\\32 units};
\node[dec, right=of d2] (d3) {Dense\\9 units};
\node[io, right=of d3] (out) {$\hat{x}_t$};
\node[box, right=of out, fill=red!8, text width=19mm] (sc) {$s_t=\frac{1}{9}\lVert \hat{x}_t-x_t\rVert_1$};
\foreach \a/\b in {in/e1,e1/e2,e2/d1,d1/d2,d2/d3,d3/out,out/sc} \draw[arr] (\a) -- (\b);
\node[font=\scriptsize\bfseries, anchor=south west] at ([yshift=1mm]in.north west) {(b) Proposed LSTM-autoencoder};
\end{tikzpicture}}
\caption{(a) Evaluation pipeline; every fitting step uses the training partition only,
and $b$ is the review budget. (b) Architecture of the proposed LSTM-autoencoder, which
scores each transaction on its own. In the window test of Section~\ref{sec:results}
the input is instead the transaction with its nine predecessors ($10\times 9$), and the
bottleneck is repeated ten times before decoding.}
\label{fig:arch}
\end{figure}
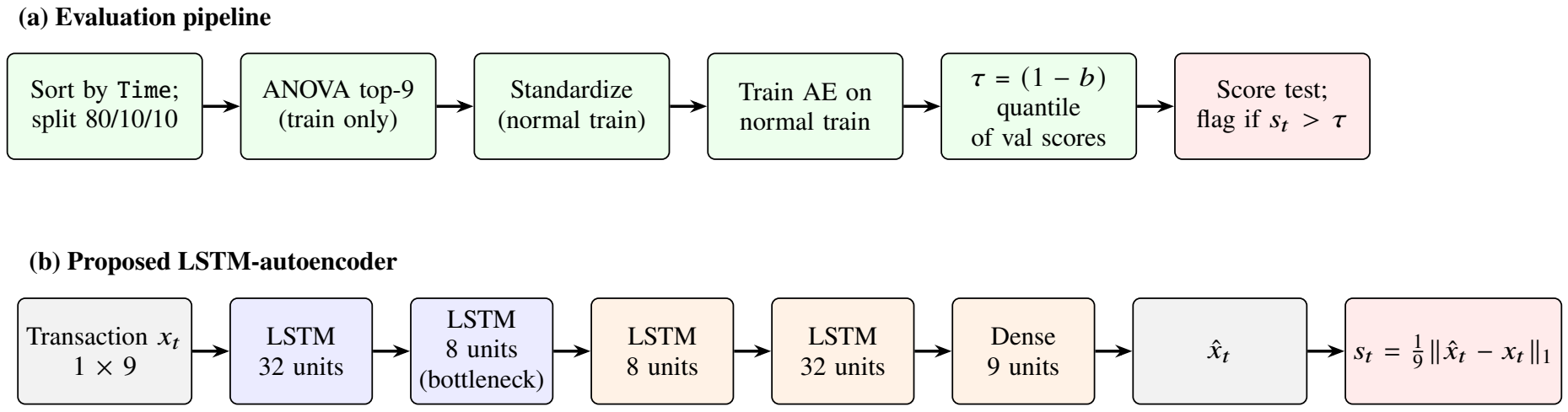

Figure~\ref{fig:arch}(a) summarizes the evaluation pipeline and
Figure~\ref{fig:arch}(b) the model. The input is a single transaction with nine
features. The encoder has two stacked LSTM layers with 32 and 8 units; the 8-unit
state is the bottleneck, smaller than the nine input features, so the network cannot
simply copy its input. The decoder mirrors the encoder (LSTM layers with 8 and 32
units) and a dense output layer returns the nine reconstructed features. With a single
time step, the LSTM layers act as gated feed-forward transformations: the cell state
starts at zero, so the forget gate has no effect, and no state is carried from one
transaction to the next. A comparison with a dense autoencoder therefore tests the
effect of gating, whereas the window test in Section~\ref{sec:results} tests the
effect of recurrence.

An autoencoder is an unsupervised model that sets its target equal to its input,
learning $h_{w,b}(X)\approx X$ for input $X=(x_1,\dots,x_n)$. The encoder maps the
input to a bottleneck representation that retains the dominant structure while
discarding redundancy; the decoder reconstructs the input from that representation.
The bottleneck acts as a regularizer: the network cannot simply memorize its input
and must instead learn generalizable regularities. When inputs are sequences, the LSTM
cell contributes a gated state that persists across time steps, mitigating the
vanishing-gradient behavior of plain recurrent units. The complete layer-wise equations for both components are given
in Appendix~\ref{app:formulation}.

\subsection{Anomaly Score and Threshold}
\label{sec:threshold}

Training minimizes mean absolute reconstruction error,
\begin{equation}
\mathrm{MAE} = \frac{1}{m}\sum_{i=1}^{m}\lvert \hat{x}_i - x_i \rvert ,
\label{eq:mae}
\end{equation}
where $x_i$ and $\hat{x}_i$ are the input and reconstructed feature values. At
inference the anomaly score of transaction $t$ is its own reconstruction error,
$s_t=\frac{1}{9}\sum_{j=1}^{9}\lvert \hat{x}_{t,j}-x_{t,j}\rvert$. In the window
test, the score is the reconstruction error at the last position of the window, so
that each transaction still receives exactly one score. Training windows are taken
from the stream of normal training transactions, whereas scoring windows are taken
from the full time-ordered stream, because labels are not available at scoring time.
This mismatch is inherent to training on normal data only, but it may itself weaken
the windowed variant, a caveat we return to in Section~\ref{sec:results}.

A transaction is flagged when its score exceeds a threshold $\tau$. We set $\tau$ on
the \emph{validation} partition, without using its labels, as the $(1-b)$ quantile of
the validation scores, where $b$ is the intended review budget, and then apply that
fixed value to the test partition without further tuning. Our main operating point
uses $b=1\%$; we also report $b=0.5\%$, $2\%$ and $5\%$. Reporting this choice matters:
for a reconstruction-based detector, the threshold is the single most consequential
decision, and a result quoted without it is not reproducible.
Section~\ref{sec:results} reports performance at the operating point so obtained and
the full precision--recall curve around it.

\section{Experiments and Results}
\label{sec:results}

\subsection{Experimental Setup}

Models were implemented in Python 3.13 \cite{python} with Keras 3.15
\cite{Kerasthe38} on TensorFlow 2.21 \cite{TensorFl63} and scikit-learn 1.9
\cite{pedregosa2011scikit}, and trained on a CPU. Hyperparameters of the proposed
model are listed in Table~\ref{tab:params}. Training uses the normal transactions of
the training partition; the last 10\% of these in time are held out to monitor
convergence, and the weights with the lowest hold-out loss are kept. For both LSTM
models the hold-out loss was still decreasing slowly at the 60-epoch limit, so early
stopping never triggered; the dense autoencoder stopped earlier. Training the proposed
model took about five times as long as the dense autoencoder, and the windowed variant
about five times as long again.

\begin{table}[htbp]
\centering
\caption{LSTM-autoencoder hyperparameters.}
\label{tab:params}
\begin{tabular}{lc}
\toprule
\textbf{Parameter} & \textbf{Value} \\
\midrule
Input & 1 transaction $\times$ 9 features \\
Encoder LSTM units & 32, 8 (bottleneck) \\
Decoder LSTM units & 8, 32 \\
Output layer & Dense, 9 units \\
LSTM activation & tanh (gates: sigmoid) \\
Trainable parameters & 12{,}777 \\
Loss function & Mean absolute error \\
Optimizer & Adam \cite{kingma2015adam}, learning rate 0.001 \\
Batch size & 256 \\
Epochs & 60 (limit; early stopping not triggered) \\
Random seeds & 5 (0--4) \\
\bottomrule
\end{tabular}
\end{table}

\paragraph{Baselines and window test.} We compare the proposed model with four
detectors that receive exactly the same nine standardized features and the same
normal training transactions, and that are thresholded in exactly the same way
(Section~\ref{sec:threshold}):
(i)~\emph{LSTM-AE with a window} (window test, RQ3): the same network given each
transaction together with the nine transactions that precede it in the stream
($10\times 9$ input, bottleneck repeated ten times before decoding);
(ii)~\emph{Dense AE}: a non-recurrent autoencoder with layers 9--32--8--32--9 (ReLU)
trained with the same loss, optimizer and stopping rule;
(iii)~\emph{Isolation Forest} \cite{liu2008isolation}, an ensemble of 200 random
trees that isolates a point by random splits and scores it by how few splits are
needed; and
(iv)~\emph{One-Class SVM} \cite{scholkopf2001estimating}, which learns a boundary
enclosing the normal training data in a kernel feature space (RBF kernel, $\nu=0.01$,
$\gamma$ set by the scikit-learn ``scale'' rule), fitted on a random sample of
20{,}000 normal training transactions because kernel training scales quadratically
with sample size. The anomaly score of the last two is the negative of their
\texttt{score\_samples} output. Each detector is run with five random seeds; for the
One-Class SVM the seed controls the training sample.

\begin{figure}[htbp]
\centering
\includegraphics[width=0.58\linewidth]{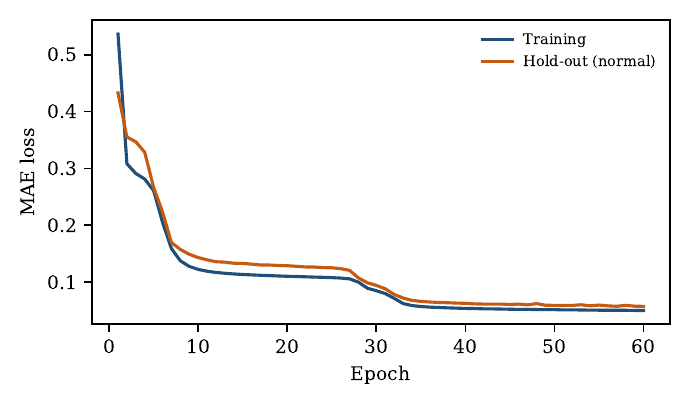}
\caption{Training and hold-out loss (MAE) of the proposed model, normal transactions
only.}
\label{fig:loss}
\end{figure}

Figure~\ref{fig:loss} shows the training and hold-out loss of the proposed model.
Both decrease steadily and the hold-out loss does not rise, indicating that the model
is not overfitting the normal class.

\subsection{Evaluation Metrics}
\label{sec:metrics}

With 492 positives among 284{,}807 records, accuracy is not a usable criterion. A
classifier that labels every transaction normal attains
$284{,}315/284{,}807 = 99.83\%$ accuracy while detecting no fraud at all; on the test
partition, where only 22 of 28{,}481 transactions are fraudulent, the same classifier
attains 99.92\%. Any accuracy figure is dominated by the majority class and conveys
almost nothing about fraud detection. We therefore do not report accuracy as a
headline result.

We report instead the quantities that determine whether such a system is deployable:
recall on the fraud class (what share of fraud is caught), precision (what share of
flagged transactions is genuinely fraudulent), their harmonic mean $F_1$, and the
\emph{review load} --- the proportion of transactions that must be inspected to
achieve the stated recall. The last is the operational constraint: an institution can
absorb a fixed number of manual reviews per day, and a detector is useful only if it
concentrates fraud within that budget. We express that concentration as the
\emph{lift}: precision divided by the fraud rate, i.e.\ how many times more likely a
flagged transaction is to be fraudulent than one chosen at random. We call the threshold chosen for a given
budget, together with the recall and precision it yields, the detector's
\emph{operating point}. A 1\% budget means that one transaction in a hundred is sent
to an analyst; it is an illustrative choice, and Table~\ref{tab:budget} reports
budgets from 0.5\% to 5\%. Because these quantities depend on the
threshold, we also report two threshold-free measures of how well the anomaly score
ranks frauds above normal transactions: the area under the precision--recall curve
(AUPRC, computed as average precision), which is the more informative of the two
under heavy imbalance \cite{saito2015precision} and whose chance level equals the
fraud rate (0.00077 on the test partition), and the area under the ROC curve.

All figures are computed on the test partition. Because it contains only 22 frauds,
one fraud more or less changes recall by 0.045; we therefore report the mean and
standard deviation over five seeds and, for the proposed model, a 95\% stratified
bootstrap interval (2{,}000 resamples of the test partition).

\subsection{Results}

\paragraph{RQ1: operating point.} Table~\ref{tab:results} gives the confusion counts
of the proposed model on the test partition at a 1\% review budget. In the
representative run it recovers \propTP{} of the 22 frauds (recall \propRecall; 95\%
bootstrap interval \propBootRecLo--\propBootRecHi) while flagging \propLoad\% of the
partition, so precision is \propPrec: roughly sixteen flagged transactions are
inspected for each fraud found, a lift of about 80 over random selection. This run
happens to recover the fewest frauds of the five seeds; across seeds, recall is
\propRecallMean{} $\pm$ \propRecallSd. Because the threshold is fixed on validation
data, the share of test transactions actually flagged varies around the nominal 1\%
(\propLoadMean{} $\pm$ \propLoadSd\%). On accuracy the trivial predictor wins
(\constAcc\% against \propAcc\%), although it detects nothing.

\begin{table}[htbp]
\centering
\caption{Operating point of the proposed model on the test partition (28{,}481
transactions, 22 frauds) at a 1\% review budget, and comparison with the trivial
constant predictor. Counts are from the run with the median AUPRC among 5 seeds;
this run recovers 16 frauds, the other seeds 17--18.}
\label{tab:results}
\begin{tabular}{lcc}
\toprule
 & \textbf{LSTM-autoencoder} & \textbf{Predict ``normal'' always} \\
\midrule
True positives & 16 & 0 \\
False negatives & 6 & 22 \\
False positives & 242 & 0 \\
True negatives & 28{,}217 & 28{,}459 \\
\midrule
Recall (fraud) & \textbf{0.727} & 0.000 \\
Precision (fraud) & 0.062 & undefined \\
$F_1$ (fraud) & \textbf{0.114} & 0.000 \\
Specificity & 0.991 & 1.000 \\
Review load & 0.91\% & 0\% \\
Lift over random selection & 80$\times$ & -- \\
Accuracy & 0.991 & 0.999 \\
\bottomrule
\end{tabular}
\end{table}

\paragraph{RQ2: comparison with standard detectors.} Table~\ref{tab:compare} compares
all detectors. At the 1\% budget they are close: in every run each detector recovers
between 16 and 18 of the 22 frauds, a spread of one or two transactions that lies well
inside the bootstrap interval, and precision lies between 0.048 and 0.091. Precision
comparisons should be read together with the realized load: the dense autoencoder
flags somewhat fewer transactions than the others. The threshold-free measures
separate the detectors more clearly. The two autoencoders rank frauds best: the
proposed model reaches an AUPRC of \propAP{} and the dense autoencoder \apDense, a
difference smaller than their seed-to-seed variation, while One-Class SVM (\apOCSVM)
and Isolation Forest (\apIF) are lower. On ROC-AUC the order is reversed (One-Class
SVM \rocOCSVM, Isolation Forest \rocIF, proposed \propROC): these detectors rarely give
a fraud a very low score, but beyond their first few alerts they mix more normal
transactions into the highest scores, which is what matters under a small budget. The
dense autoencoder has the same layer widths as the proposed model but roughly one
tenth of its parameters and no gates; the gating of the LSTM layers therefore offers
no advantage.

\begin{table}[htbp]
\centering
\caption{Comparison of unsupervised detectors on the test partition (mean $\pm$ standard
deviation over 5 seeds). All models use the same nine features, are trained on normal
training transactions only, and are thresholded on the validation partition at a 1\%
review budget; ``Load'' is the share of test transactions actually flagged. AUPRC and
ROC-AUC do not depend on the threshold.}
\label{tab:compare}
\setlength{\tabcolsep}{3pt}
\resizebox{\linewidth}{!}{%
\begin{tabular}{lcccccc}
\toprule
\textbf{Detector} & \textbf{AUPRC} & \textbf{ROC-AUC} & \textbf{Recall@1\%} & \textbf{Precision@1\%} & \textbf{$F_1$@1\%} & \textbf{Load@1\%} \\
\midrule
LSTM-AE (proposed) & 0.504 $\pm$ 0.037 & 0.932 $\pm$ 0.032 & 0.78 $\pm$ 0.04 & 0.063 $\pm$ 0.014 & 0.116 $\pm$ 0.024 & 1.00 $\pm$ 0.23\% \\
LSTM-AE + window of 10 (test) & 0.282 $\pm$ 0.031 & 0.932 $\pm$ 0.024 & 0.80 $\pm$ 0.02 & 0.063 $\pm$ 0.003 & 0.117 $\pm$ 0.006 & 0.98 $\pm$ 0.05\% \\
Dense AE (non-recurrent) & 0.526 $\pm$ 0.134 & 0.949 $\pm$ 0.012 & 0.76 $\pm$ 0.04 & 0.074 $\pm$ 0.012 & 0.135 $\pm$ 0.020 & 0.81 $\pm$ 0.12\% \\
Isolation Forest & 0.254 $\pm$ 0.083 & 0.975 $\pm$ 0.002 & 0.77 $\pm$ 0.00 & 0.065 $\pm$ 0.004 & 0.120 $\pm$ 0.007 & 0.92 $\pm$ 0.06\% \\
One-Class SVM & 0.387 $\pm$ 0.057 & 0.978 $\pm$ 0.003 & 0.82 $\pm$ 0.00 & 0.070 $\pm$ 0.003 & 0.128 $\pm$ 0.005 & 0.91 $\pm$ 0.04\% \\
\bottomrule
\end{tabular}}
\end{table}

\paragraph{RQ3: temporal context.} Giving the same network the nine preceding
transactions as context does not improve recall at the 1\% budget (\recWin{} against
\propRecallMean, within one fraud) and reduces the AUPRC by about 45\% (\apWin{}
against \propAP). On this dataset context from the global transaction stream acts as
noise rather than signal, which is consistent with the absence of cardholder
identifiers: neighboring transactions in the stream generally belong to different
cardholders. Part of the drop may also reflect the difference between normal-only
training windows and mixed scoring windows (Section~\ref{sec:threshold}); either way,
the window brings no benefit in the setting a practitioner would deploy.

\begin{figure}[htbp]
\centering
\includegraphics[width=0.62\linewidth]{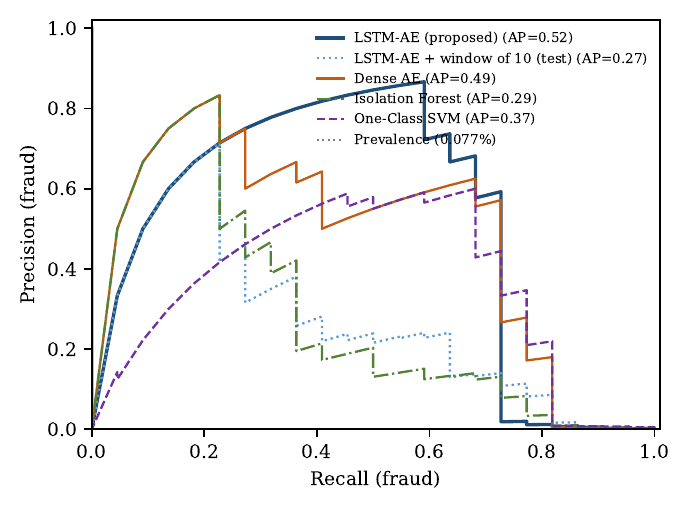}
\caption{Precision--recall curves on the test partition (median-AUPRC run of each
detector). The dotted line is the fraud rate.}
\label{fig:pr}
\end{figure}

\begin{figure}[htbp]
\centering
\includegraphics[width=0.62\linewidth]{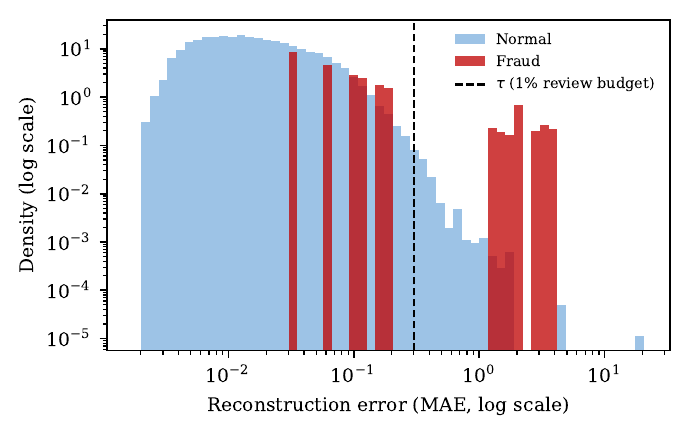}
\caption{Reconstruction error of normal and fraudulent test transactions under the
proposed model (median-AUPRC run); the dashed line is the threshold for a 1\% review
budget.}
\label{fig:hist}
\end{figure}

\paragraph{Smaller budgets.} Figure~\ref{fig:pr} shows the precision--recall curves.
After its first few alerts, the proposed model keeps a precision between about 0.6 and
0.9 up to a recall of about 0.7 and then collapses below 0.05. The dense autoencoder
peaks lower but degrades more gradually; Isolation Forest is the most precise detector
for its first few alerts but falls off quickly; and the windowed variant stays well
below the proposed model up to a recall of 0.7, exceeding it only marginally beyond,
where every detector's precision is below 0.1. The practical consequence appears in
Table~\ref{tab:budget}: at a nominal budget of 0.2\%, which flags about one test
transaction in a thousand, the model still recovers about two thirds of the frauds,
and more than half of its alerts are genuine (a lift of several hundred). Raising the
budget beyond 1\% adds little recall, because a few frauds receive scores inside the
bulk of the normal distribution (Fig.~\ref{fig:hist}); in the representative run,
every detected fraud scores more than four times the threshold, while the six missed
frauds lie inside the bulk of normal scores. The realized load falls below the
nominal budget at the smallest budgets because the extreme upper tail of validation
scores is slightly heavier than that of the test period.

\begin{table}[htbp]
\centering
\caption{Proposed model at different review budgets (test partition, mean $\pm$ standard
deviation over 5 seeds). The threshold is the $(1-b)$ quantile of validation scores;
``Load'' is the mean share of test transactions actually flagged, and ``Lift'' is mean
precision divided by the test fraud rate (approximate).}
\label{tab:budget}
\begin{tabular}{lcccc}
\toprule
\textbf{Budget $b$} & \textbf{Load} & \textbf{Recall} & \textbf{Precision} & \textbf{Lift} \\
\midrule
0.1\% & 0.03\% & 0.29 $\pm$ 0.07 & 0.739 $\pm$ 0.059 & $\approx$957 \\
0.2\% & 0.10\% & 0.68 $\pm$ 0.08 & 0.553 $\pm$ 0.084 & $\approx$716 \\
0.5\% & 0.39\% & 0.76 $\pm$ 0.04 & 0.155 $\pm$ 0.034 & $\approx$201 \\
1\% & 1.00\% & 0.78 $\pm$ 0.04 & 0.063 $\pm$ 0.014 & $\approx$81 \\
2\% & 2.06\% & 0.78 $\pm$ 0.04 & 0.030 $\pm$ 0.004 & $\approx$38 \\
5\% & 4.88\% & 0.83 $\pm$ 0.04 & 0.013 $\pm$ 0.001 & $\approx$17 \\
\bottomrule
\end{tabular}
\end{table}

\subsection{Limitations}

Two limitations qualify these results. First, the evidence comes from a single
two-day dataset with PCA-obscured features, no cardholder identifiers and only 22 test
frauds, so small differences between detectors should not be read as rankings, and
per-account sequence models remain untested. Second, the architecture was not tuned
and the input features were screened with training labels; a larger search and a
fully unsupervised pipeline on all predictors could change the absolute figures.

\section{Conclusion}
\label{sec:conclusion}

We evaluated an unsupervised LSTM-autoencoder for credit card fraud screening under a
strictly temporal, leakage-free protocol and characterized it by its operating point
rather than by an aggregate score. Trained on legitimate transactions alone and
thresholded on a separate validation period, it recovers nearly four in five of the
frauds in the held-out period while flagging about 1\% of transactions (RQ1).
Isolation Forest, One-Class SVM and a dense autoencoder achieve the same recall within
one or two frauds, and the dense autoencoder ranks frauds as well as the LSTM model
(RQ2). A window of preceding transactions from the global stream worsens rather than
improves the ranking (RQ3).

Three implications follow for practice. First, reconstruction error is a usable triage
signal: at a review load of about one transaction in a hundred, fraud is concentrated
roughly 80-fold among the alerts, and at about one in a thousand, most alerts are
genuine while about two thirds of frauds are still caught. Second, a small dense
autoencoder is sufficient on data of this kind; recurrent layers are justified only
where sequences carry real behavioral information, such as per-cardholder histories.
Third, evaluations should report recall at an explicit review budget, on a period that
follows the training data and against simple baselines; at a positive rate of 0.173\%,
a constant predictor scores 99.83\% accuracy while detecting nothing. Future work
should build windows per cardholder on data that provide account identifiers, and
test adaptive thresholds that track drift in transaction behavior.

\begin{credits}
\subsubsection{\ackname} 
This research is funded by Vietnam National University HoChiMinh City (VNU-HCM) under grant number DS2025-28-04.

\subsubsection{Use of generative AI.} The authors used large language models to assist
in re-implementing and running the revised experiments and in editing the manuscript.
The authors reviewed and take responsibility for the content of this paper.

\subsubsection{Code and data availability.} The dataset is publicly available
\cite{dal2015calibrating}. The code and per-run results used for all tables and
figures are available from the corresponding author on request.

\subsubsection{\discintname} The authors declare no competing interests.
\end{credits}

\phantomsection\pdfbookmark[1]{References}{references}
\bibliographystyle{splncs04}
\bibliography{refs}

@ARTICLE{paper1,
  author={Hnamte, Vanlalruata and Nhung-Nguyen, Hong and Hussain, Jamal and Hwa-Kim, Yong},
  journal={IEEE Access}, 
  title={A Novel Two-Stage Deep Learning Model for Network Intrusion Detection: LSTM-AE}, 
  year={2023},
  volume={11},
  number={},
  pages={37131-37148},
  doi={10.1109/ACCESS.2023.3266979}}

@misc{Kerasthe38,
author = {{Chollet, Fran{\c{c}}ois and others}},
title = {Keras 3: the {Python} deep learning {API}},
howpublished = {\url{https://keras.io/}},
year = {2025},
note = {Version 3.15, accessed 27 November 2026}
}

@misc{TensorFl63,
author = {{TensorFlow Developers}},
title = {{TensorFlow}},
howpublished = {\url{https://www.tensorflow.org/}},
year = {2025},
note = {Version 2.21, accessed 27 November 2026}
}

@misc{python,
  author       = {{Python Software Foundation}},
  title        = {Python Programming Language -- Official Website},
  year         = {2024},
  url          = {https://www.python.org/},
  note         = {Accessed: 2025-07-29}
}

@article{chandola2009anomaly,
  title={Anomaly detection: A survey},
  author={Chandola, Varun and Banerjee, Arindam and Kumar, Vipin},
  journal={ACM computing surveys (CSUR)},
  volume={41},
  number={3},
  pages={1--58},
  year={2009},
  publisher={ACM}
}

@book{tsay2005analysis,
  title={Analysis of financial time series},
  author={Tsay, Ruey S},
  year={2005},
  publisher={John Wiley \& Sons}
}

@inproceedings{scholkopf2001estimating,
  title={Estimating the support of a high-dimensional distribution},
  author={Sch{\"o}lkopf, Bernhard and Platt, John C and Shawe-Taylor, John and Smola, Alex J and Williamson, Robert C},
  booktitle={Advances in neural information processing systems},
  pages={626--632},
  year={2001}
}

@inproceedings{liu2008isolation,
  title={Isolation forest},
  author={Liu, Fei Tony and Ting, Kai Ming and Zhou, Zhi-Hua},
  booktitle={2008 Eighth IEEE International Conference on Data Mining},
  pages={413--422},
  year={2008},
  organization={IEEE}
}

@article{ahmed2016survey,
  title={A survey of network anomaly detection techniques},
  author={Ahmed, Mahmoud and Mahmood, Anwar and Hu, Jiankun},
  journal={Journal of Network and Computer Applications},
  volume={60},
  pages={19--31},
  year={2016},
  publisher={Elsevier}
}

@article{hochreiter1997long,
  title={Long short-term memory},
  author={Hochreiter, Sepp and Schmidhuber, J{\"u}rgen},
  journal={Neural computation},
  volume={9},
  number={8},
  pages={1735--1780},
  year={1997},
  publisher={MIT press}
}

@inproceedings{malhotra2015long,
  title={Long short term memory networks for anomaly detection in time series},
  author={Malhotra, Pankaj and Vig, Lovekesh and Shroff, Gautam and Agarwal, Puneet},
  booktitle={Proceedings of the 23rd European Symposium on Artificial Neural Networks (ESANN)},
  year={2015}
}

@inproceedings{hundman2018detecting,
  title={Detecting spacecraft anomalies using {LSTMs} and nonparametric dynamic thresholding},
  author={Hundman, Kyle and Constantinou, Valerio and Laporte, Christina and Colwell, Ian and Soderstrom, Taylor},
  booktitle={Proceedings of the 24th ACM SIGKDD International Conference on Knowledge Discovery \& Data Mining},
  pages={387--395},
  year={2018}
}

@inproceedings{zhao2019pyod,
  title={PyOD: A Python toolbox for scalable outlier detection},
  author={Zhao, Yue and Nasrullah, Zain and Li, Zheng},
  booktitle={Proceedings of the Machine Learning Research},
  volume={98},
  pages={15--21},
  year={2019}
}

@misc{chalapathy2019deeplearninganomalydetection,
      title={Deep Learning for Anomaly Detection: A Survey}, 
      author={Raghavendra Chalapathy and Sanjay Chawla},
      year={2019},
      eprint={1901.03407},
      archivePrefix={arXiv},
      primaryClass={cs.LG},
      url={https://arxiv.org/abs/1901.03407}, 
}

@article{jiang2023uaadfdnet,
  title={Credit Card Fraud Detection Based on Unsupervised Attentional Anomaly Detection Network},
  author={Jiang, Shuai and Dong, Ruijuan and Wang, Jun and Xia, Mingming},
  journal={Systems},
  volume={11},
  number={6},
  pages={305},
  year={2023},
  publisher={MDPI},
  doi={10.3390/systems11060305},
  url={https://www.mdpi.com/2079-8954/11/6/305}
}

@article{ergen2017unsupervised,
  title={Unsupervised and Semi-supervised Anomaly Detection with {LSTM} Neural Networks},
  author={Ergen, Timur and Mirza, Ali H. and Kozat, Suleyman S.},
  journal={arXiv preprint arXiv:1710.09207},
  year={2017},
  url={https://arxiv.org/abs/1710.09207}
}

@article{branco2020interleaved,
  title={Interleaved Sequence {RNNs} for Fraud Detection},
  author={Branco, Bernardo and Abreu, Pedro and Gomes, Ana Sofia and Almeida, Mario Silva Costa and Ascensao, Jose Tomas and Bizarro, Pedro},
  journal={arXiv preprint arXiv:2002.05988},
  year={2020},
  url={https://arxiv.org/abs/2002.05988}
}

@article{saravanan2023tsigan,
  title={{TSI-GAN}: Unsupervised Time Series Anomaly Detection using Convolutional Cycle-Consistent Generative Adversarial Networks},
  author={Saravanan, S. S. and Luo, Tianqi and Ngo, Minh Vu},
  journal={arXiv preprint arXiv:2303.12952},
  year={2023},
  url={https://arxiv.org/abs/2303.12952}
}

@article{MALEKI2021107443,
title = {Unsupervised anomaly detection with {LSTM} autoencoders using statistical data-filtering},
journal = {Applied Soft Computing},
volume = {108},
pages = {107443},
year = {2021},
issn = {1568-4946},
doi = {https://doi.org/10.1016/j.asoc.2021.107443},
url = {https://www.sciencedirect.com/science/article/pii/S1568494621003665},
author = {Sepehr Maleki and Sasan Maleki and Nicholas R. Jennings}
}

@ARTICLE{3,
  author={Hochreiter, Sepp and Schmidhuber, Jürgen},
  journal={Neural Computation}, 
  title={Long Short-Term Memory}, 
  year={1997},
  volume={9},
  number={8},
  pages={1735-1780},
  doi={10.1162/neco.1997.9.8.1735}}

@inproceedings{dal2015calibrating,
  author    = {Dal Pozzolo, Andrea and Caelen, Olivier and Johnson, Reid A. and Bontempi, Gianluca},
  title     = {Calibrating Probability with Undersampling for Unbalanced Classification},
  booktitle = {2015 IEEE Symposium Series on Computational Intelligence (SSCI)},
  pages     = {159--166},
  year      = {2015},
  address   = {Cape Town, South Africa},
  publisher = {IEEE},
  doi       = {10.1109/SSCI.2015.33}
}

@article{pedregosa2011scikit,
  author  = {Pedregosa, Fabian and Varoquaux, Ga{\"e}l and Gramfort, Alexandre and Michel, Vincent and Thirion, Bertrand and Grisel, Olivier and Blondel, Mathieu and Prettenhofer, Peter and Weiss, Ron and Dubourg, Vincent and Vanderplas, Jake and Passos, Alexandre and Cournapeau, David and Brucher, Matthieu and Perrot, Matthieu and Duchesnay, {\'E}douard},
  title   = {Scikit-learn: Machine Learning in {P}ython},
  journal = {Journal of Machine Learning Research},
  volume  = {12},
  pages   = {2825--2830},
  year    = {2011}
}

@article{saito2015precision,
  author  = {Saito, Takaya and Rehmsmeier, Marc},
  title   = {The Precision-Recall Plot Is More Informative than the {ROC} Plot When Evaluating Binary Classifiers on Imbalanced Datasets},
  journal = {PLoS ONE},
  volume  = {10},
  number  = {3},
  pages   = {e0118432},
  year    = {2015},
  doi     = {10.1371/journal.pone.0118432}
}

@inproceedings{kingma2015adam,
  author    = {Kingma, Diederik P. and Ba, Jimmy},
  title     = {Adam: A Method for Stochastic Optimization},
  booktitle = {3rd International Conference on Learning Representations (ICLR)},
  year      = {2015}
}

\appendix
\section{Model Formulation}
\label{app:formulation}

\subsection{Autoencoder}

The forward pass of layer $\ell+1$ is
\begin{equation}
\alpha^{(\ell+1)} = f\!\left(W^{\ell}\alpha^{\ell} + b^{\ell}\right),
\end{equation}
where $f$ is the activation, $W^\ell$ the weight matrix and $b^\ell$ the bias of
layer $\ell$. Training minimizes the reconstruction error between input and output.
We use the mean absolute error of Eq.~\eqref{eq:mae}.
Figure~\ref{fig:arch}(b) shows the encoder--bottleneck--decoder structure used in this paper.

\subsection{LSTM Cell}

Given input $x_t$ and previous states $(h_{t-1}, c_{t-1})$, the cell computes
\begin{align}
f_t &= \sigma\!\left(W_f\,[h_{t-1}, x_t] + b_f\right), \\
i_t &= \sigma\!\left(W_i\,[h_{t-1}, x_t] + b_i\right), \\
\tilde{c}_t &= \tanh\!\left(W_c\,[h_{t-1}, x_t] + b_c\right), \\
c_t &= f_t \odot c_{t-1} + i_t \odot \tilde{c}_t, \\
o_t &= \sigma\!\left(W_o\,[h_{t-1}, x_t] + b_o\right), \\
h_t &= o_t \odot \tanh(c_t),
\end{align}
where $\sigma$ is the logistic sigmoid and $\odot$ denotes elementwise product.

\end{document}